\documentclass{article}
    \usepackage{spconf,amsmath,amssymb,graphicx}
    \usepackage[T1]{fontenc}

    \usepackage{booktabs,multirow,array,tabularx}
    \usepackage[table]{xcolor}
    \usepackage{stfloats}
    \usepackage{url}
    \usepackage{xspace}
    
    \definecolor{pivotBlue}{RGB}{55,113,180}
    \definecolor{pivotOrange}{RGB}{225,126,47}
    \definecolor{pivotGreen}{RGB}{76,145,91}
    \definecolor{pivotGray}{RGB}{243,245,247}
    \newcommand{\method}{PIVOT\xspace}
    \newcommand{\ptop}{\mathcal G_t^{\mathrm P}}

    \title{PIVOT: LOCAL ADAPTATION WITH GLOBAL INTENT\\
    FOR HUMAN-AWARE VISION-LANGUAGE NAVIGATION}
\name{\shortstack{Zejun Wei$^{1}$ \quad Jiehao Luo$^{2}$ \quad Jintao Cheng$^{3}$ \quad Shiyang Chen$^{4}$ \\
Weiqi Wang$^{1}$ \quad Bohan Guo$^{5}$ \quad Jianyuan Ni$^{6}$ \quad Xiaoyu Tang$^{2}$}%
\thanks{Corresponding author: Xiaoyu Tang
(tangxy@scnu.edu.cn).}\vspace{-10pt}}
\address{\parbox[t]{\dimexpr\textwidth-2\tabcolsep\relax}{\centering\fontsize{11}{12}\selectfont
$^{1}$School of Data Science and Engineering, Xingzhi College, South China Normal University\\
$^{2}$School of Electronic Science and Engineering, South China Normal University\\
$^{3}$The Hong Kong University of Science and Technology\\
$^{4}$Universidad Carlos III de Madrid \quad
$^{5}$University of Malaya \quad $^{6}$Dakota State University
}}

\begin{document}
    \ninept
\raggedbottom
\clubpenalty=10000
\widowpenalty=10000
\setlength{\textfloatsep}{8pt plus 2pt minus 2pt}
\setlength{\dbltextfloatsep}{8pt plus 2pt minus 2pt}
\setlength{\floatsep}{6pt plus 2pt minus 2pt}
\setlength{\intextsep}{8pt plus 2pt minus 2pt}
    \setcounter{dbltopnumber}{1}
    \maketitle

    \begin{figure*}[!b]
    \centering
    \includegraphics[width=\textwidth]{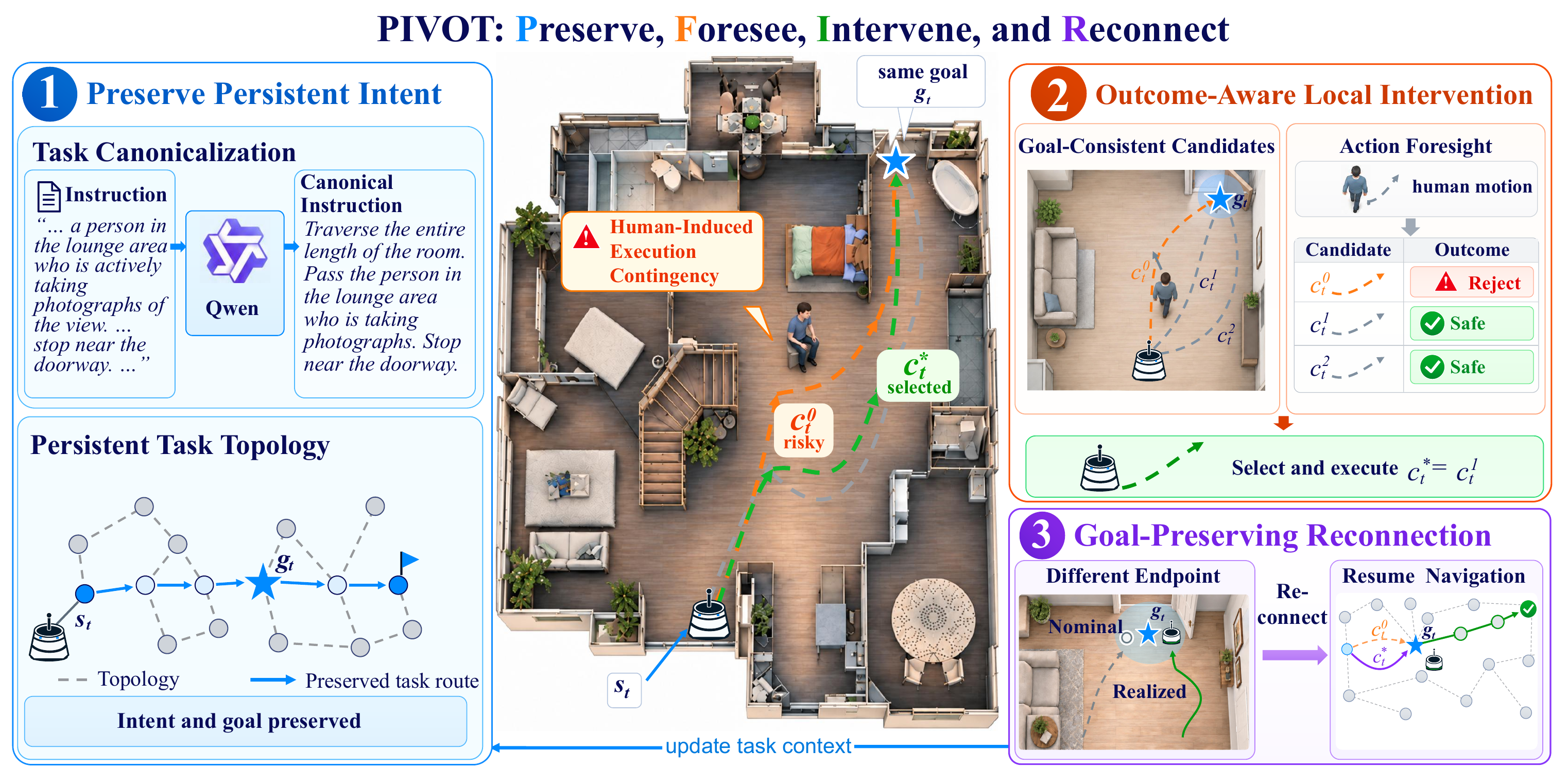}
    \caption{Overview of \method. Task Canonicalization and Persistent Task Topology preserve the goal; Outcome-Aware Local Intervention adapts its execution to human dynamics; Goal-Preserving Reconnection aligns the realized state with the ongoing task.}
    \label{fig:overview}
    \end{figure*}

\begin{abstract}
Vision-language navigation in dynamic social environments requires
robots to adapt local execution to human interactions while preserving
the original navigation intent. Existing advances in multimodal
understanding and human-aware navigation improve responses to humans,
yet the connection between local adaptation and continued task
execution remains underexplored. We present \method, an intent-preserving
framework organized around Preserve, Foresee, Intervene, and Reconnect.
\method anticipates outcomes across alternative executions toward the
same goal to guide local intervention. Goal-preserving reconnection
then aligns the resulting state with the ongoing task, enabling
continued navigation after local adaptation. Extensive experiments on HA-VLNCE demonstrate
PIVOT's state-of-the-art performance in improving navigation success
and reducing collisions.
\end{abstract}

    \begin{figure*}[!t]
    \centering
    \includegraphics[width=\textwidth]{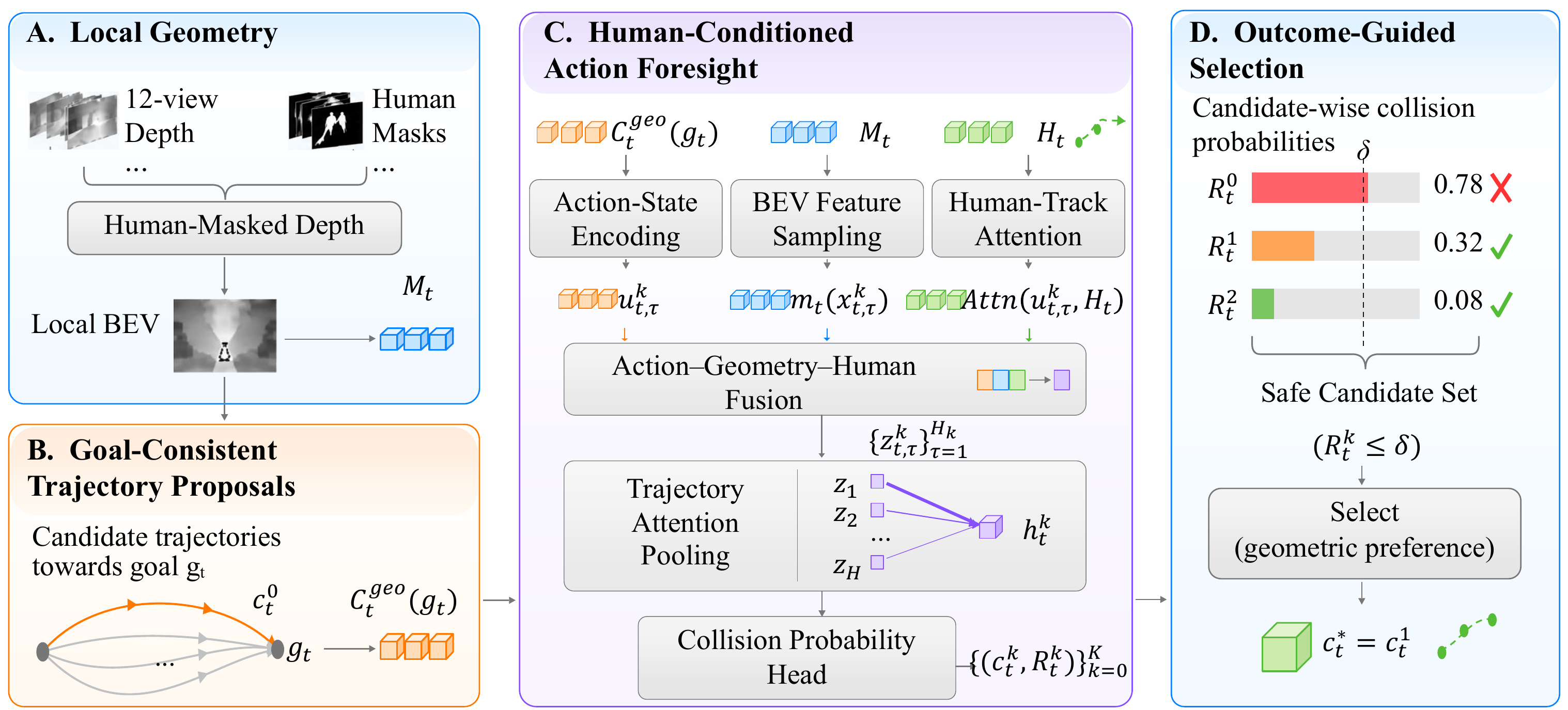}
    \caption{Outcome-Aware Local Intervention. Local Geometry supports Goal-Consistent Trajectory Proposals. Human-Conditioned Action Foresight predicts candidate collision risks, and Outcome-Guided Selection chooses an execution toward the same goal.}
    \label{fig:foresight}
    \end{figure*}


\section{Introduction}
Human-aware vision-language navigation (VLN) requires robots to
follow natural-language instructions while responding to human
activity and interaction in shared environments.
Persistent topological representations support task progress and
long-horizon reasoning~\cite{krantz2021waypoint,chen2022duet,an2023bevbert,an2023etpnav},
but human interactions require robots to adapt local execution
while maintaining continuity in the overall navigation task.

Human interaction can invalidate how a task is executed while
its underlying intent remains intact. We call this mismatch a
\emph{human-induced execution contingency}: the task remains valid,
but its current physical realization becomes infeasible.
Existing human-aware navigation methods improve the understanding
of human behavior, motion reasoning, and interaction-aware
planning~\cite{xu2026hcsg,chen2019crowdrobot}.
However, they do not explicitly distinguish local interaction
conflicts from the high-level navigation intent that should
remain unchanged after the conflict.

We present \method, a framework that separates local conflict
resolution from high-level navigation intent.
Organized around \emph{Preserve, Foresee, Intervene, and Reconnect},
\method considers alternative executions as possible futures of the
same ongoing task. Human-Conditioned Action Foresight anticipates
how these futures may unfold through the joint influence of the
physical environment, human behavior, and the robot's own actions.
These predictions guide selective intervention toward a safe,
goal-consistent realization that advances the task (Fig.~\ref{fig:foresight}).
Goal-Preserving Reconnection then aligns the realized state with
the persistent navigation context. By coupling prospective
reasoning with task reconnection, \method enables local adaptation
to sustain long-horizon progress amid dynamic human--robot
interactions.

Our contributions are threefold. First, we introduce \method,
a framework for human-aware VLN that couples local adaptation
to human interactions with the preservation of global navigation intent.
Second, we introduce human-conditioned action foresight to predict
collision probabilities across alternative execution futures and
guide selective local intervention. Third, we develop goal-preserving
reconnection to align post-intervention states with the persistent
task topology, enabling the navigator to continue the original task
from the realized state.
\method achieves state-of-the-art performance on HA-VLNCE.
On Validation Unseen, it improves success rate (SR) by 9.7\%
and reduces collision rate (CR) and total collision rate (TCR)
by 9.5\% and 39.1\% relative to HCSG, respectively.
    \section{Related Work}
\noindent\textbf{Vision-language navigation.}
R2R~\cite{anderson2018r2r} and VLN-CE~\cite{krantz2020vlnce}
establish discrete and continuous navigation benchmarks.
Topological methods organize navigation through
graphs~\cite{krantz2021waypoint,chen2022duet,an2023bevbert,an2023etpnav,peng2026dgnav},
but human dynamics can disrupt inter-node execution.
Mem2Ego~\cite{zhang2025mem2ego}, Uni-NaVid~\cite{zhang2025uninavid},
and AgentVLN~\cite{xin2026agentvln} advance memory-based decisions,
video-based action modeling, and modular execution, respectively.
\method focuses on preserving task continuity through human-induced
local adaptations.

\noindent\textbf{Human-aware and social navigation.}
HA-VLN introduces dynamic humans and human-centered
instructions~\cite{li2024havln,dong2025havlnbenchmark}.
Surveys examine human--robot collaboration in VLN~\cite{yakolli2025survey}
and behavior understanding for socially compliant navigation~\cite{moller2021humanaware}.
Human motion prediction~\cite{rudenko2020motion}, including dynamics-aware
forecasting with Trajectron++~\cite{salzmann2020trajectronpp}, supports
anticipatory navigation. HCSG integrates human semantics and geometric
forecasting into topological planning~\cite{xu2026hcsg}.
NavThinker uses action-conditioned world models to anticipate scene
dynamics and guide social navigation~\cite{hu2026navthinkeractionconditionedworldmodels}.
\method couples risk-aware trajectory selection with post-intervention
reconnection to preserve navigation goals and task continuity.
    \begin{table*}[!t]
\centering
\caption{\textbf{Comparison on HA-VLNCE.} SR and CR are proportions.
Values are rounded to three decimals; parentheses show relative improvements
over HCSG using unrounded PIVOT results. Best values are bold.}
\label{tab:main}
\setlength{\tabcolsep}{5.2pt}
\renewcommand{\arraystretch}{1.12}
\begin{tabularx}{\textwidth}{
@{} l @{\,\hspace{0.8em}}
*{6}{>{\centering\arraybackslash}X}
@{}
}
\toprule[1.2pt]
\multirow{2}{*}{\textbf{Models}}
& \multicolumn{3}{c}{\textbf{Validation Seen}}
& \multicolumn{3}{c}{\textbf{Validation Unseen}} \\
\cmidrule(l{0.8em}r{0.8em}){2-4}
\cmidrule(l{0.8em}r{0.8em}){5-7}
& \textbf{TCR}$\downarrow$
& \textbf{CR}$\downarrow$
& \textbf{SR}$\uparrow$
& \textbf{TCR}$\downarrow$
& \textbf{CR}$\downarrow$
& \textbf{SR}$\uparrow$ \\
\midrule
HA-VLN-CMA~\cite{li2024havln}
& 63.090 & 0.770 & 0.050
& 47.060 & 0.770 & 0.070 \\
HA-VLN-CMA-DA~\cite{li2024havln}
& 17.450 & 0.610 & 0.170
& 27.250 & 0.690 & 0.090 \\
HA-VLN-VL~\cite{li2024havln}
& 4.440 & 0.520 & 0.200
& 6.630 & 0.590 & 0.140 \\
ETPNav~\cite{an2023etpnav}
& 4.070 & 0.430 & 0.240
& 6.940 & 0.580 & 0.170 \\
GridMM~\cite{wang2023gridmm}
& 3.920 & 0.450 & 0.240
& 5.760 & 0.590 & 0.180 \\
BEVBert~\cite{an2023bevbert}
& 3.640 & 0.460 & 0.270
& 4.710 & 0.550 & 0.210 \\
DGNav~\cite{peng2026dgnav}
& 4.159 & 0.567 & 0.292
& 7.260 & 0.672 & 0.216 \\
HCSG~\cite{xu2026hcsg}
& 3.630 & 0.340 & 0.290
& 5.020 & 0.360 & 0.240 \\
\midrule
\rowcolor{gray!20}
\textbf{PIVOT}
& \textbf{1.658}\,($\downarrow$54.3\%)
& \textbf{0.286}\,($\downarrow$15.9\%)
& \textbf{0.305}\,($\uparrow$5.0\%)
& \textbf{3.059}\,($\downarrow$39.1\%)
& \textbf{0.326}\,($\downarrow$9.5\%)
& \textbf{0.263}\,($\uparrow$9.7\%) \\
\bottomrule[1.2pt]
\end{tabularx}
\end{table*}

\section{Method}
\subsection{Problem Formulation}
At time $t$, the agent receives instruction $I$, observation
$o_t$, and pose $s_t$. Its Persistent Task Topology
$\ptop$ summarizes task progress, selects high-level goal
$g_t$, and emits nominal connector $c_t^0$.
A \emph{human-induced execution contingency} occurs when
$g_t$ remains valid while $c_t^0$ becomes locally infeasible.
The objective is therefore to preserve $g_t$ while adapting
only its affected local execution.
    
\subsection{Task Canonicalization and Persistent Intent}
Task Canonicalization maps a raw HA-R2R instruction $I$ from
HA-VLNCE to $\widetilde I=C_\phi(I)$, where $C_\phi$ uses
Qwen3-VL-8B with a fixed prompt. We summarize its operative
constraints with the following compact prompt:
\emph{``Rewrite the HA-R2R instruction as a concise chronological
navigation command using only stated facts. Preserve every route
event and its action--direction--landmark relations,
navigation-relevant human cues at the route step where they apply,
and the original stop, wait, or remain semantics. Remove only
non-navigational narration and unsupported speculation; do not add
route elements or terminal actions.''}
Fig.~\ref{fig:overview} illustrates the resulting transformation
with an input--output example.

Persistent Task Topology maintains visited nodes, prospective
waypoints, and instruction progress, preserving the selected
goal $g_t$ throughout each local intervention. We initialize
the navigator from DGNav and adapt its final global graph-reasoning
layer and action-selection head to canonicalized HA-R2R
instructions using navigation imitation learning. The adapted
navigator is frozen during foresight training and serves as
the reference policy for reconnection training.

\subsection{Goal-Consistent Trajectory Proposals}
\label{sec:trajectory-proposals}
For the selected goal $g_t$, \method constructs local
alternatives to the nominal connector $c_t^0$ using
geometry recovered from current multi-view depth observations.

Let $\widetilde D_t^{(v)}$ denote the depth observation from
view $v$ after excluding human-associated regions. Depth from
12 surrounding views is unprojected into local 3D points and
rasterized into a robot-centered bird's-eye-view (BEV) occupancy map:
\begin{equation}
\mathcal M_t =
\operatorname{Rasterize}
\left(
\bigcup_v \Pi_v^{-1}(\widetilde D_t^{(v)})
\right).
\label{eq:localbev}
\end{equation}
The resulting BEV provides a local geometric scaffold for
proposing physically realizable executions.

Using forward steps of 0.25 m and turns of 15 degrees,
\method constructs a local action graph over free space in
$\mathcal M_t$ and searches from the current pose for
alternative paths to the selected goal $g_t$.
\begin{equation}
\mathcal C_t^{\rm geo}(g_t) =
\left\{
c_t^k \in \operatorname{Generate}(\mathcal M_t,g_t)
\;\middle|\;
\Gamma(c_t^k,g_t)=1
\right\}.
\label{eq:geocandidates}
\end{equation}
The candidate pool retains the nominal connector $c_t^0$
and up to seven alternatives, each containing 1--40 atomic
actions. For each alternative, $\Gamma(\cdot)$ preserves
the selected goal identity and constrains terminal position
and heading errors to within 0.25 m and 30 degrees of the
nominal target pose.

\subsection{Human-Conditioned Action Foresight}
\label{sec:action-foresight}
Each candidate $c_t^k=(a_{t,1}^k,\ldots,a_{t,H_k}^k)$ is a
length-bounded local trajectory evaluated once over its complete
action sequence before execution. Training labels cover the same
trajectory.

Each action token $\mathbf u_{t,\tau}^k$ encodes the primitive's
type, projected position and heading, induced motion, and temporal
progress. LR-ASPP MobileNetV3-Large predicts human masks from RGB.
Depth-based localization and cross-view fusion provide human
observations. The action token is fused with the resulting human
cues $\mathcal H_t$ and BEV features sampled at its projected position:
\begin{equation}
\mathbf z_{t,\tau}^k =
F\!\left(
\mathbf u_{t,\tau}^k,
\mathbf m_t(x_{t,\tau}^k),
\operatorname{Attn}(\mathbf u_{t,\tau}^k,\mathcal H_t)
\right).
\label{eq:fusion}
\end{equation}

These tokens trace the interaction between planned robot motion,
local geometry, and human dynamics along the candidate future.
Positional encoding preserves execution order, and learned
attention pooling summarizes the sequence into a trajectory
representation $\mathbf h_t^k$.

The foresight head predicts a calibrated path-level collision
probability from the trajectory representation $\mathbf h_t^k$:
\begin{equation}
\begin{aligned}
R_t^k
&= P\!\left(
y_{t,k}^{\rm col}=1
\mid c_t^k,\mathcal M_t,\mathcal H_t
\right),\\
\mathcal C_t^{\rm safe}(g_t)
&= \left\{
c_t^k\in\mathcal C_t^{\rm geo}(g_t)
\;\middle|\; R_t^k\leq\delta
\right\}.
\end{aligned}
\label{eq:outcomes}
\end{equation}
Here, $y_{t,k}^{\rm col}$ denotes collision during execution
and $\delta$ is a threshold selected on the validation split.

Among accepted alternatives, selection prioritizes no waiting,
fewer actions, smaller lateral deviations, and fewer turns.
If none qualifies, the navigator retains the nominal execution.

The foresight model is trained offline with a weighted binary objective
on replay trajectories from the HA-R2R training split. Affine-logit
calibration uses trajectories from a scene-disjoint held-out split.
Threshold selection maximizes
retained safe paths while keeping their collision rate no higher
than that of nominal connectors. Future outcomes provide training
targets only; online inputs comprise current RGB-D geometry,
human motion cues, and candidate actions.

\subsection{Goal-Preserving Reconnection}
Local intervention preserves $g_t$ but can change the arrival
pose and observation, yielding a realized handoff state
$s_{t+\Delta}^{\rm real}$ different from its nominal counterpart
$s_{t+\Delta}^{\rm nom}$. Goal-Preserving Reconnection aligns
this state with the persistent task context to continue navigation.

Reconnection updates node features and local connectivity from
the realized pose and observation, preserving task context for
the adapted navigator's next decision. The existing global
action-selection head predicts the next high-level action over
STOP and all valid unvisited topology nodes.

Training uses actual handoff states, with teacher continuations
recomputed from those states. Ordinary handoffs additionally use
ten fixed pose perturbations: yaw rotations of $\pm15^\circ/\pm30^\circ$,
backward shifts of 0.25/0.50 m, and left/right shifts of 0.25/0.50 m
paired with inward rotations of $15^\circ/30^\circ$, respectively.
Training updates the 
global graph-reasoning layer and the action-selection head:
\begin{equation}
\mathcal L_{\rm rec}
= \mathcal L_{\rm cont}
+ 0.25\mathcal L_{\rm keep}
+ 0.5\mathcal L_{\rm handoff}.
\label{eq:recloss}
\end{equation}
$\mathcal L_{\rm cont}$ combines multi-positive cross-entropy
over teacher-valid continuations with a $0.2$-weighted STOP loss.
On ordinary handoffs, $\mathcal L_{\rm keep}$ preserves the frozen
navigator's action distribution, while $\mathcal L_{\rm handoff}$
matches its nominal prediction to the adapted navigator's prediction
under a task-preserving pose perturbation. Both use temperature-scaled
KL divergence with $T=1.5$ over shared valid actions.

  \begin{table}[!t]
\centering
\caption{Cumulative system ablation on Validation Unseen.
SR and CR are percentages.}
\label{tab:ablation}
\setlength{\tabcolsep}{2.2pt}
\renewcommand{\arraystretch}{1.06}
\begin{tabularx}{\columnwidth}{@{}Xccc@{}}
\toprule
Setting & SR $\uparrow$ & CR $\downarrow$ & TCR $\downarrow$ \\
\midrule
DGNav
& 21.64 & 67.17 & 7.260 \\
+ Task Canonicalization
& 24.18 & 61.96 & 7.206 \\
+ Outcome-Aware Local Intervention
& 25.94 & 33.77 & 3.577 \\
+ Goal-Preserving Reconnection
& \textbf{26.32} & \textbf{32.58} & \textbf{3.059} \\
\bottomrule
\end{tabularx}
\end{table}

\begin{table}[!t]
\centering
\caption{Local intervention analysis.}
\label{tab:local_intervention}
\setlength{\tabcolsep}{2.2pt}
\renewcommand{\arraystretch}{1.10}
\begin{tabularx}{\columnwidth}{@{}Xr@{}}
\toprule
Metric & Result \\
\midrule
Collision Recall $\uparrow$
& \textbf{91.74\%} \\
Collision AUPRC $\uparrow$
& \textbf{0.8983} \\
Collision-free Detour Success $\uparrow$
& \textbf{80.39\%} \\
\bottomrule
\end{tabularx}
\end{table}

\begin{figure}[t]
\centering
\includegraphics[width=0.95\columnwidth]{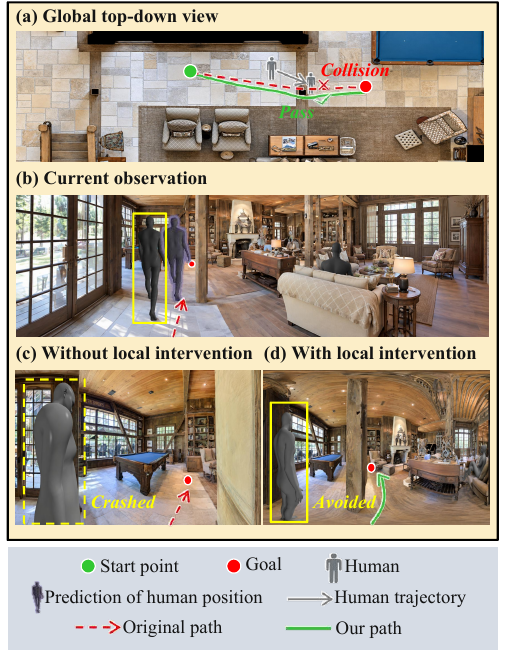}
\caption{Same-goal collision avoidance. The nominal connector
$c_t^0$ collides with a moving human; \method selects $c_t^*$
to bypass the interaction region and reach the same goal $g_t$.}
\label{fig:cases}
\end{figure}

\section{Experiments}

\subsection{Setup and Metrics}
We evaluate \method on HA-VLNCE~\cite{dong2025havlnbenchmark} in
Habitat~\cite{savva2019habitat}.
We reproduce DGNav~\cite{peng2026dgnav}; GridMM and HCSG results
are from HCSG~\cite{xu2026hcsg}, and other baselines from the
HA-VLN benchmark~\cite{dong2025havlnbenchmark}.
We report SR, CR, and TCR. SR measures collision-free task completion,
while CR and TCR measure the proportion of episodes with
collisions and the overall collision frequency, respectively.

\subsection{Main Results}
Table~\ref{tab:main} shows that \method leads all three metrics
on both Validation Seen and Unseen.
On Unseen, it improves SR by 9.7\% and reduces CR and TCR
by 9.5\% and 39.1\% relative to HCSG, respectively,
and reduces TCR by 57.9\% relative to DGNav.

\subsection{Ablation Study}
Table~\ref{tab:ablation} evaluates the cumulative contributions
of the three functional stages.
Task Canonicalization with navigator adaptation raises SR
from 21.64\% to 24.18\%.
Adding Outcome-Aware Local Intervention
(Secs.~\ref{sec:trajectory-proposals}--\ref{sec:action-foresight})
provides the largest collision reduction: CR decreases by
28.19 percentage points and TCR by 50.4\%.
Goal-Preserving Reconnection further improves task completion
and collision control, supporting continuation from the realized state.

\subsection{Local Intervention Analysis}
On scene-disjoint validation replay paths, Human-Conditioned
Action Foresight achieves 91.74\% collision recall and 0.8983
area under the precision--recall curve (AUPRC) (Table~\ref{tab:local_intervention}). On Validation Unseen,
80.39\% of executed non-default interventions reach and commit
the selected goal without collision during the detour.
Fig.~\ref{fig:cases} contrasts nominal-path collision with a
successful same-goal bypass. Avoiding collision-prone connectors
can prevent repeated collisions, helping explain the TCR reduction.

\subsection{Computational Overhead}
\method concentrates additional computation at infrequent high-level
decisions. In matched nominal-path runs on an NVIDIA A100 40GB,
an episode averages 8.8 high-level decisions over 74.3 primitive
actions. The additional 166.9 ms per decision therefore corresponds
to approximately 19.8 ms of amortized computation per primitive
action. Simulation-inclusive primitive-action execution remains
essentially unchanged (44.7 vs.\ 44.3 ms).

    \section{Conclusion}
    \method couples outcome-aware local intervention with goal-pre\-serving
    reconnection to sustain navigation through human-induced execution
    contingencies. By anticipating execution risks and reconnecting the
    realized state to the ongoing task, it turns local adaptation into
    continued task progress, improving both completion and collision control.
    
    \clearpage
    \bibliographystyle{IEEEbib}
    \bibliography{references}
    \end{document}